\documentclass[10pt]{article}
\usepackage[T1]{fontenc}
\usepackage[utf8]{inputenc}
\usepackage{textcomp,amsmath,amssymb}
\usepackage{arxiv}
\usepackage{graphicx,booktabs,longtable,array,multirow,calc,pdflscape}
\usepackage{caption}
\usepackage{rotating}
\usepackage{placeins}
\usepackage{refcount}
\DeclareCaptionFont{tablecaption}{\fontsize{10}{12}\selectfont}
\usepackage[super,sort&compress]{natbib}
\setcitestyle{comma}
\usepackage[hidelinks]{hyperref}
\usepackage{microtype}
\title{Artificial Intelligence-Based Carotid Plaque Risk Stratification in Ultrasound: A Large-Scale Multi-Center Retrospective and Prospective Study}
\author{\mbox{Tianhong Tang\textsuperscript{1*}},\hspace{0.25em}
\mbox{Zhiyuan Zhu\textsuperscript{2,3*}},\hspace{0.25em}
\mbox{Jiongquan Chen\textsuperscript{2,3*}},\hspace{0.25em}
\mbox{Xinling Meng\textsuperscript{4*}},\hspace{0.25em}
\mbox{Tong Zhang\textsuperscript{2,3*}},\hspace{0.25em}
\mbox{Junxuan Yu\textsuperscript{2,3}},\hspace{0.25em}
\mbox{Qiongying Ni\textsuperscript{2,3}},\hspace{0.25em}
\mbox{Tuhang Shao\textsuperscript{2,3}},\hspace{0.25em}
\mbox{Haoxin Xu\textsuperscript{5}},\hspace{0.25em}
\mbox{Jian Wang\textsuperscript{6}},\hspace{0.25em}
\mbox{Luping Zhou\textsuperscript{2,3}},\hspace{0.25em}
\mbox{Tong Han\textsuperscript{7}},\hspace{0.25em}
\mbox{Yuhao Huang\textsuperscript{8}},\hspace{0.25em}
\mbox{Zhonglin Xiao\textsuperscript{3}},\hspace{0.25em}
\mbox{Wenbin Chen\textsuperscript{1}},\hspace{0.25em}
\mbox{Ningning Tang\textsuperscript{1}},\hspace{0.25em}
\mbox{Mengna Zhang\textsuperscript{1}},\hspace{0.25em}
\mbox{Shuqi Yu\textsuperscript{1}},\hspace{0.25em}
\mbox{Ying Li\textsuperscript{1}},\hspace{0.25em}
\mbox{Chunyan Niu\textsuperscript{1}},\hspace{0.25em}
\mbox{Lifang Yang\textsuperscript{1}},\hspace{0.25em}
\mbox{Ang Zhang\textsuperscript{9,10}},\hspace{0.25em}
\mbox{Yuxue Wang\textsuperscript{11}},\hspace{0.25em}
\mbox{Rongliang Zhang\textsuperscript{11}},\hspace{0.25em}
\mbox{Xue Wang\textsuperscript{11}},\hspace{0.25em}
\mbox{Weiqun Ding\textsuperscript{12}},\hspace{0.25em}
\mbox{Yanqiu Xie\textsuperscript{13}},\hspace{0.25em}
\mbox{Jianwei Sun\textsuperscript{14}},\hspace{0.25em}
\mbox{Hongli Li\textsuperscript{15}},\hspace{0.25em}
\mbox{Rongping Ning\textsuperscript{16}},\hspace{0.25em}
\mbox{Jiaxu Li\textsuperscript{17}},\hspace{0.25em}
\mbox{Yongqiong Li\textsuperscript{18}},\hspace{0.25em}
\mbox{Yu Wang\textsuperscript{19}},\hspace{0.25em}
\mbox{Dudu Liu\textsuperscript{20}},\hspace{0.25em}
\mbox{Tao Tan\textsuperscript{20}},\hspace{0.25em}
\mbox{Qiong Wang\textsuperscript{21\#}},\hspace{0.25em}
\mbox{Junbo Chen\textsuperscript{4\#}},\hspace{0.25em}
\mbox{Yongping Lu\textsuperscript{11\#}},\hspace{0.25em}
\mbox{Xin Yang\textsuperscript{2,3\#}},\hspace{0.25em}
\mbox{Yong Jiang\textsuperscript{1\#}}}
\date{}

\begin{document}
\maketitle
\begin{center}\footnotesize
\textsuperscript{1}\emph{Department of Ultrasound, Fuwai Shenzhen Hospital, Chinese Academy of Medical Sciences, Shenzhen, China}\par
\vspace{-4pt}
\textsuperscript{2}\emph{Ultra-X AI Lab, School of Biomedical Engineering, Medical School, Shenzhen University, Guangdong, China}\par
\vspace{-4pt}
\textsuperscript{3}\emph{School of Biomedical Engineering, Medical School, Shenzhen University, Guangdong, China}\par
\vspace{-4pt}
\textsuperscript{4}\emph{School of Biomedical Engineering, South-Central Minzu University, Hubei, China}\par
\vspace{-4pt}
\textsuperscript{5}\emph{Department of Statistics and Data Science, College of Science, Southern University of Science and Technology, Shenzhen, China}\par
\vspace{-4pt}
\textsuperscript{6}\emph{College of Computer Science and Software Engineering, Shenzhen University, Guangdong, China}\par
\vspace{-4pt}
\textsuperscript{7}\emph{Cancer center, Union Hospital, Huazhong University of Science and Technology, Wuhan, China}\par
\vspace{-4pt}
\textsuperscript{8}\emph{Centre for Artificial Intelligence and Robotics, Hong Kong Institute of Science \& Innovation, Chinese Academy of Sciences, Hong Kong, China}\par
\vspace{-4pt}
\textsuperscript{9}\emph{School of Electronics and Communication Engineering, Sun Yat-sen University, Shenzhen, China}\par
\vspace{-4pt}
\textsuperscript{10}\emph{Shenzhen RayShape Medical Technology Co., Ltd, Shenzhen, 518071, China}\par
\vspace{-4pt}
\textsuperscript{11}\emph{Department of Ultrasound imaging, Affiliated Hospital of Yunnan University, Yunnan, China}\par
\vspace{-4pt}
\textsuperscript{12}\emph{Ultrasound Department, Mojiang Hani Autonomous County People's Hospital, Yunnan, China}\par
\vspace{-4pt}
\textsuperscript{13}\emph{Department of Ultrasonography, Hekou Yao Autonomous County People's Hospital, Yunnan, China}\par
\vspace{-4pt}
\textsuperscript{14}\emph{Department of Ultrasonography, The Fifth Affiliated Hospital of Kunming Medical University, Yunnan, China}\par
\vspace{-4pt}
\textsuperscript{15}\emph{Department of Ultrasonography, Dehong Prefecture People\textquotesingle s Hospital, Yunnan, China}\par
\vspace{-4pt}
\textsuperscript{16}\emph{Ultrasound Department, The Third People's Hospital of Yunnan Province, Yunnan, China}\par
\vspace{-4pt}
\textsuperscript{17}\emph{Ultrasound Department, Tengchong People's Hospital, Yunnan, China}\par
\vspace{-4pt}
\textsuperscript{18}\emph{Department of Ultrasonography, Songming County People's Hospital, Yunnan, China}\par
\vspace{-4pt}
\textsuperscript{19}\emph{Department of Ultrasound Medicine, Xiangyang Central Hospital, Hubei University of Arts and Science, Hubei, China}\par
\vspace{-4pt}
\textsuperscript{20}\emph{Faculty of Applied Sciences, Macao Polytechnic University, Macao}\par
\vspace{-4pt}
\textsuperscript{21}\emph{Shenzhen Key Laboratory of Virtual Reality and Human Interaction Technology, Instituteof Advanced Technology, Chinese Academy of Sciences, Shenzhen, China}\par
\vspace{-4pt}
\par\vspace{2pt}\textsuperscript{*}Equal contribution. \textsuperscript{\#}Corresponding authors.\end{center}

\begin{abstract}
Carotid plaque rupture is a leading cause of ischemic stroke, yet the
heterogeneity and complex morphology of plaques contribute to
substantial diagnostic uncertainty. We developed a multi-view deep
learning model (MVP) for carotid plaque risk assessment using ultrasound
images, aiming to assist clinical plaque risk stratification. A total of
4,536 images from 2,019 participants across 10 Chinese hospitals were
used for model development and testing. On the internal test set, MVP
achieved an AUC of 0.922 (95\% CI: 0.884--0.953), outperforming the best
middle and junior radiologists (AUC: 0.841 and 0.722). On the external
test set, MVP achieved an AUC of 0.869 (95\% CI: 0.818--0.916),
outperforming all middle and junior radiologists. AI-assisted diagnosis
substantially improved radiologists\textquotesingle{} performance, with
average ACC gains of 21\% and 22\% for middle radiologists on the
internal and external test sets, respectively, and 31\% and 16\% for
junior radiologists. Explainability analyses further demonstrated the
model\textquotesingle s capacity to integrate complementary multi-view
information for improved diagnostic accuracy, reinforcing its clinical
applicability. These findings highlight the value of AI-based multi-view
analysis as a decision-support tool that can mitigate diagnostic
subjectivity and reduce missed diagnoses among junior and middle
radiologists.
\end{abstract}

\section{Introduction}

Stroke is a leading cause of mortality and disability
globally,\cite{ref1,ref2} with an increasing incidence in
developing countries. Ischemic stroke is the most common type of stroke
and is often associated with carotid plaque
status,\cite{ref3,ref4,ref5} where plaque rupture can trigger platelet
aggregation and thrombus formation, leading to small artery
occlusion.\cite{ref6} Accurate characterization of plaque
high-risk features is essential for assessing stroke risk and enabling
timely clinical intervention.

Ultrasound (US) is the first-line imaging modality for plaque risk
evaluation due to its real-time, non-invasive, and radiation-free
nature.\cite{ref7} However, the accuracy of ultrasound
examination can be influenced by the experience of radiologists. Complex
pathological features, such as lipid-rich necrotic cores and intraplaque
neovascularization, pose additional diagnostic
challenges.\cite{ref8} Less experienced radiologists are more
likely to encounter interpretation difficulties and diagnostic errors,
which delay timely intervention and raise the risk of cerebrovascular
events.\cite{ref9,ref10}

Recent advances in artificial intelligence (AI) have shown promise for
automated carotid plaque assessment.\cite{ref11,ref12,ref13} Various
architectures have been proposed for this task, including Faster R-CNN
for longitudinal views,\cite{ref14} dynamic contrast-enhanced
frameworks for transverse videos,\cite{ref15} and hybrid
detection-classification models.\cite{ref16,ref17,ref18} Nevertheless,
most existing approaches rely on single-view analysis, which limits
comprehensive evaluation and introduces potential diagnostic bias.

Ultrasound clinical guidelines consistently emphasize that multi-view
imaging is essential for accurate lesion assessment and
diagnosis.\cite{ref9,ref19} In carotid plaque evaluation,
longitudinal views provide critical morphological information, whereas
transverse views allow precise assessment of thickness and
stenosis.\cite{ref20,ref21} Single-view analysis remains vulnerable
to artifacts such as oblique sectioning and partial volume
effects\cite{ref22,ref23} whereas multi-view integration provides
complementary perspectives, enables mutual validation between views to
enhance accuracy, reduce missed diagnoses, and improve diagnostic
reproducibility.\cite{ref24}

The aim of this study is to develop a multi-view AI model for the
automatic identification of high-risk imaging features of carotid
plaques on B-mode ultrasound (MVP). which integrates information from
longitudinal and transverse views of carotid to stratify plaques into
low-risk and high-risk according to ultrasound imaging features. The
study further aims to evaluate the diagnostic performance of MVP and to
conduct interpretability analyses.

\section{Results}

\subsection{Study Population and Dataset}

This study enrolled a total of 2,019 participants, including 1,017
patients from one internal center and 1,002 patients from nine external
centers. The characteristics of participants from internal center are
summarized in Table~\ref{tab:1}, patients with low-risk plaques
(63.76\ensuremath{\pm}10.73 years) were younger than patients with high-risk plaques
(70.14\ensuremath{\pm}8.59 years). The sex distribution between low-risk and high-risk
patients showed a significant difference (p \textless{} 0.01), males
accounted for 81.9\% of the high-risk group, which was higher than the
67.7\% observed in the low-risk group. Compared with other
comorbidities, both groups showed a high prevalence of hypertension
(low-risk = 70.4\%, high-risk = 76.1\%), with the prevalence being 5.7\%
higher in patients with high-risk plaques. Supplementary
Material Table S1, S10, and S11 summarize the demographic information
for all cases, high-risk cases, and low-risk cases, respectively, from
each center on the external test set. Supplementary Material
Table S12 summarize the demographic information on the external reader
study test set.

\begin{table}[!htbp]
\centering
\captionsetup{width=\linewidth}
\caption{Characteristics of patients with low-risk and
high-risk in the internal dataset.}\label{tab:1}
\begingroup
\small
\setlength{\tabcolsep}{3pt}
\begin{tabular}{@{}
  >{\raggedright\arraybackslash}p{(\linewidth - 6\tabcolsep) * \real{0.2828}}
  >{\raggedright\arraybackslash}p{(\linewidth - 6\tabcolsep) * \real{0.2512}}
  >{\raggedright\arraybackslash}p{(\linewidth - 6\tabcolsep) * \real{0.2826}}
  >{\raggedright\arraybackslash}p{(\linewidth - 6\tabcolsep) * \real{0.1834}}@{}}

\toprule\noalign{}
\begin{minipage}[b]{\linewidth}\raggedright
\end{minipage} & \begin{minipage}[b]{\linewidth}\raggedright
Low Risk

(n=862)
\end{minipage} & \begin{minipage}[b]{\linewidth}\raggedright
High Risk

(n=155)
\end{minipage} & \begin{minipage}[b]{\linewidth}\raggedright
P-value
\end{minipage} \\
\midrule\noalign{}
\textbf{Age(years)}

(Mean\ensuremath{\pm}SD) & 63.76\ensuremath{\pm}10.73 & 70.14\ensuremath{\pm}8.59 & \emph{p} \textless{}
0.01\textsuperscript{*} \\
\textbf{Sex} & & & \multirow{3}{=}{\emph{p} \textless{}
0.01\textsuperscript{\ensuremath{\dagger}}} \\
Male & 584(67.7\%) & 127(81.9\%) \\
Female & 278(32.3\%) & 28(18.1\%) \\
\textbf{BMI (kg/m\textsuperscript{2})}

(Mean\ensuremath{\pm}SD) & 25.01\ensuremath{\pm}3.27 & 24.49\ensuremath{\pm}2.90 & \emph{p} =
0.057\textsuperscript{*} \\
\textbf{Smoking} & & & \multirow{3}{=}{\emph{p} \textless{}
0.01\textsuperscript{\ensuremath{\dagger}}} \\
Never smoker & 532(61.7\%) & 71(45.8\%) \\
Current/former smoker & 330(38.3\%) & 84(54.2\%) \\
\textbf{Alcohol} & & & \emph{p} \textless{} 0.01\textsuperscript{\ensuremath{\dagger}} \\
Never drinker & 691(80.2\%) & 108(69.7\%) & \\
Current/former drinker & 171(19.8\%) & 47(30.3\%) & \\
\textbf{Comorbidities} & & & \\
Hypertension & 607(70.4\%) & 118(76.1\%) & \emph{p} =
0.17\textsuperscript{\ensuremath{\dagger}} \\
Diabetes mellitus & 333(38.6\%) & 78(50.3\%) & \emph{p} \textless{}
0.01\textsuperscript{\ensuremath{\dagger}} \\
Hyperlipidaemia & 488(56.6\%) & 90(58.1\%) & \emph{p} =
0.74\textsuperscript{\ensuremath{\dagger}} \\
\bottomrule
\end{tabular}\par\vspace{3pt}
\noindent\begin{minipage}{\linewidth}\footnotesize\raggedright\itshape
Data are presented as mean \ensuremath{\pm} standard deviation, median. SD standard
deviation, BMI body mass index.

*Mann--Whitney U test, \textsuperscript{\ensuremath{\dagger}}Chi-Square test, p
\textless{} 0.05 was considered statistically significant.
\end{minipage}\par
\endgroup
\end{table}

\subsection{Comparison between MVP and Single-view Models}

We constructed two single-view plaque vulnerability classification
models based on ResNet-18 pretrained on ImageNet: a Longitudinal-View
Classification model (LVC) and a Transverse-View Classification model
(TVC). For a fair comparison, LVC and TVC were intermediate pretrained
on multi-view carotid US dataset and fine-tuned on specific view. On
internal testing set, MVP achieved an AUC of 0.922 (95\% CI:
0.884--0.953), which was higher than LVC (0.804; 95\% CI: 0.722--0.872,
p \textless{} 0.01) and TVC (0.813; 95\% CI: 0.740--0.876, p \textless{}
0.01). MVP also achieved a sensitivity of 86.5\% and specificity of
87.4\%, with an overall accuracy of 87.3\%. In contrast, LVC achieved a
sensitivity of 75.0\%, specificity of 75.4\%, and accuracy of 75.3\%,
while TVC demonstrated lower performance with sensitivity of 80.8\%,
specificity of 70.4\%, and accuracy of 72.5\%. In addition, class
imbalance as an inherent challenge in plaque classification task, we
adopted BACC to access model performance under imbalance data. MVP
obtained a BACC of 87.0\%, compared with 75.2\% and 75.6\% for LVC and
TVC, demonstrating its robustness in handling data imbalance.
Table~\ref{tab:2} illustrate additional details of the model's
performance. In addition, to further investigate the effectiveness of
our method and the contribution of each module in the workflow, a series
of comparative and ablation experiments were conducted, with the results
provided in Table S5 of the Supplementary Material.

\begin{table}[!htbp]
\centering
\captionsetup{width=\linewidth}
\caption{Performance of MVP, single-view models, and
radiologists on internal testing set (95\% CI).}\label{tab:2}
\begingroup
\fontsize{8}{9}\selectfont
\setlength{\parskip}{0pt}
\setlength{\tabcolsep}{1.5pt}
\renewcommand{\arraystretch}{1.0}
\newcommand{\metric}[2]{\shortstack[c]{#1\\[-1pt]{\fontsize{7}{8}\selectfont (#2)}}}
\begin{tabular*}{\linewidth}{@{\extracolsep{\fill}}l*{9}{c}@{}}
\toprule
 & ACC$\uparrow$ & SEN$\uparrow$ & SPE$\uparrow$ & AUC$\uparrow$ & BACC$\uparrow$ & PPV$\uparrow$ & NPV$\uparrow$ & P1\textsuperscript{\#} & P2\textsuperscript{*} \\
\midrule

\multicolumn{10}{@{}l}{\textbf{AI models}} \\
\textbf{MVP} & \metric{87.3}{83.3-91.2} & \metric{86.5}{76.3-94.7} & \metric{87.4}{82.7-91.7} & \metric{0.922}{0.884-0.953} & \metric{87.0}{81.6-92.1} & \metric{64.3}{52.4-75.7} & \metric{96.1}{93.0-98.4} & / & / \\[2pt]
\textbf{LVC} & \metric{75.3}{70.5-80.1} & \metric{75.0}{62.5-86.0} & \metric{75.4}{69.5-81.0} & \metric{0.804}{0.722-0.872} & \metric{75.2}{68.5-81.6} & \metric{44.3}{34.1-55.0} & \metric{92.0}{87.7-95.9} & \textless0.01 & / \\[2pt]
\textbf{TVC} & \metric{72.5}{67.3-77.7} & \metric{80.8}{69.2-90.5} & \metric{70.4}{64.0-76.8} & \metric{0.813}{0.740-0.876} & \metric{75.6}{69.1-81.6} & \metric{41.6}{31.6-51.4} & \metric{93.3}{89.1-96.9} & \textless0.01 & / \\[2pt]
\multicolumn{10}{@{}l}{\textbf{Radiologists}} \\
\textbf{S1} & \metric{83.6}{78.9-88.0} & \metric{90.3}{81.6-97.8} & \metric{81.9}{76.4-86.9} & \metric{0.929}{0.898-0.957} & \metric{86.1}{81.1-90.5} & \metric{56.6}{46.5-66.7} & \metric{97.0}{94.2-99.4} & 0.66 & \multirow{2}{*}{0.01} \\[2pt]
\textbf{S1+MVP} & \metric{88.8}{84.9-92.4} & \metric{98.0}{93.8-100} & \metric{86.4}{81.5-90.9} & \metric{0.959}{0.928-0.982} & \metric{92.2}{89.0-95.0} & \metric{65.3}{55.4-76.1} & \metric{99.4}{98.2-100} & 0.04 &  \\[2pt]
\textbf{S2} & \metric{85.2}{80.9-89.6} & \metric{73.0}{60.8-84.3} & \metric{88.4}{83.7-92.6} & \metric{0.847}{0.785-0.900} & \metric{80.7}{74.5-86.7} & \metric{62.3}{50.0-74.6} & \metric{92.6}{89.0-95.9} & \textless0.01 & \multirow{2}{*}{0.56} \\[2pt]
\textbf{S2+MVP} & \metric{87.2}{82.9-91.6} & \metric{98.0}{93.2-100} & \metric{84.4}{79.1-89.4} & \metric{0.977}{0.952-0.994} & \metric{91.2}{87.8-94.2} & \metric{62.2}{51.5-72.3} & \metric{99.4}{98.1-100} & 0.03 &  \\[2pt]
\textbf{S3} & \metric{87.6}{83.3-92.0} & \metric{65.3}{51.8-78.0} & \metric{93.4}{89.7-96.9} & \metric{0.901}{0.854-0.947} & \metric{79.4}{72.4-86.1} & \metric{72.3}{59.5-84.9} & \metric{91.1}{87.3-94.7} & \textless0.46 & \multirow{2}{*}{\textless0.01} \\[2pt]
\textbf{S3+MVP} & \metric{96.4}{94.0-98.4} & \metric{90.3}{82.2-97.8} & \metric{97.9}{95.8-99.5} & \metric{0.984}{0.971-0.995} & \metric{94.1}{89.9-97.9} & \metric{92.1}{83.9-98.5} & \metric{97.5}{95.2-99.5} & \textless0.01 &  \\[2pt]
\textbf{M1} & \metric{68.9}{63.3-74.9} & \metric{92.3}{84.7-98.3} & \metric{62.8}{56.2-69.5} & \metric{0.841}{0.787-0.886} & \metric{77.5}{72.4-82.4} & \metric{39.3}{30.9-48.3} & \metric{96.9}{93.9-99.3} & \textless0.01 & \multirow{2}{*}{\textless0.01} \\[2pt]
\textbf{M1+MVP} & \metric{93.6}{90.4-96.4} & \metric{94.2}{86.5-100} & \metric{93.4}{89.6-96.9} & \metric{0.987}{0.976-0.996} & \metric{93.8}{89.8-97.1} & \metric{79.0}{68.4-89.3} & \metric{98.4}{96.3-100} & \textless0.01 &  \\[2pt]
\textbf{M2} & \metric{62.9}{57.0-68.5} & \metric{76.9}{65.3-87.5} & \metric{59.3}{52.0-66.0} & \metric{0.752}{0.675-0.817} & \metric{68.1}{61.1-74.8} & \metric{33.0}{25.2-41.6} & \metric{90.7}{85.4-95.3} & \textless0.01 & \multirow{2}{*}{\textless0.01} \\[2pt]
\textbf{M2+MVP} & \metric{80.8}{75.7-85.7} & \metric{98.0}{93.6-100} & \metric{76.3}{70.6-82.0} & \metric{0.911}{0.875-0.940} & \metric{87.2}{83.3-90.7} & \metric{52.0}{42.0-62.0} & \metric{99.3}{97.9-100} & 0.62 &  \\[2pt]
\textbf{J1} & \metric{47.0}{41.0-53.4} & \metric{82.6}{71.7-91.8} & \metric{37.6}{31.1-44.7} & \metric{0.689}{0.616-0.763} & \metric{60.1}{54.2-66.2} & \metric{25.7}{19.5-32.7} & \metric{89.2}{82.7-95.2} & \textless0.01 & \multirow{2}{*}{\textless0.01} \\[2pt]
\textbf{J1+MVP} & \metric{84.4}{80.1-88.8} & \metric{96.1}{90.2-100} & \metric{81.4}{76.1-86.4} & \metric{0.959}{0.907-0.993} & \metric{88.7}{84.8-92.4} & \metric{57.4}{47.6-68.0} & \metric{98.7}{96.8-100} & 0.21 &  \\[2pt]
\textbf{J2} & \metric{70.9}{65.3-76.5} & \metric{63.4}{50.8-76.3} & \metric{72.8}{66.8-79.3} & \metric{0.722}{0.636-0.795} & \metric{68.1}{60.9-75.4} & \metric{37.9}{27.8-48.8} & \metric{88.4}{83.2-92.9} & \textless0.01 & \multirow{2}{*}{\textless0.01} \\[2pt]
\textbf{J2+MVP} & \metric{94.8}{92.0-97.2} & \metric{96.1}{90.5-100} & \metric{94.4}{91.2-97.4} & \metric{0.974}{0.938-0.999} & \metric{95.3}{91.9-98.0} & \metric{81.9}{72.1-90.9} & \metric{98.9}{97.3-100} & 0.03 &  \\[2pt]
\bottomrule
\end{tabular*}\par\vspace{3pt}
\noindent\begin{minipage}{\linewidth}\footnotesize\raggedright\itshape
\# P-value of DeLong pair test between MVP and Radiologist; *
P-value of McNemar pair test between Radiologist and MVP-assisted. ACC, accuracy; SEN, sensitivity; SPE, specificity; AUC, area under
the receiver operating characteristic curve; BACC, balanced accuracy;
PPV, positive predictive value; NPV, negative predictive value; S1-S3,
Senior radiologists 1-3; M1-M2, Middle radiologists 1-2; J1-J2, Junior
radiologists 1-2.
\end{minipage}\par
\endgroup
\end{table}

\begin{figure}[!tbp]
\centering
\includegraphics[width=\linewidth,height=.55\textheight,keepaspectratio]{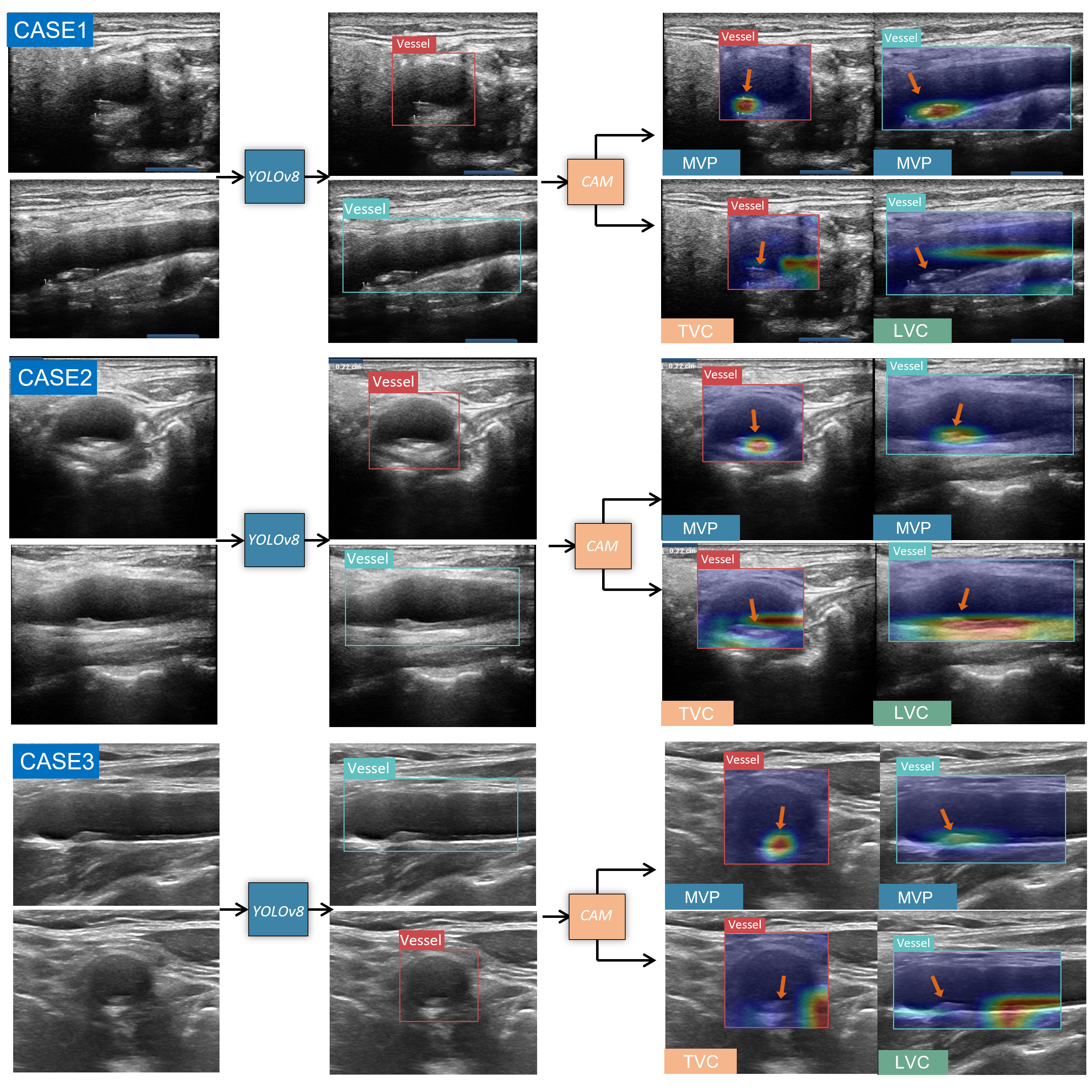}
\caption{Class Activation Mapping (CAM) visualization of the
AI models. Each case locates the vessel through the detector (middle
column). CAM is used to show the area most relevant to the decision. As
shown in the last two columns, Multi-View Plaque (MVP) classification
model accurately highlights the plaque, while Longitudinal-View
Classification (LVC) model and Transverse-View Classification (TVC)
model show less precise localization.}
\label{fig:1}
\end{figure}

To investigate the mechanism underlying this performance disparity, we
employed Class Activation Mapping\cite{ref34} (CAM) to explain
the model's decision-making process. The last two columns of
Figure~\ref{fig:1} highlight the key image regions that the model relied
on for diagnosis. In LVC and TVC, these highlights were often
concentrated in areas irrelevant to plaque. In contrast, MVP
consistently concentrated its attention on target plaques. This provides
evidence that the multi-view model enhances plaque localization accuracy
within each view. These factors explain its diagnostic advantage and
provide the model with a degree of interpretability.
Supplementary Material Figures S10 and S11 display additional
CAM results from the MVP model.

\subsection{Comparison of MVP and Radiologists on the Internal Test Set}

We compared the diagnostic performance of MVP with seven radiologists
with different levels of clinical experience (two junior radiologists,
two middle radiologists, and three senior radiologists). As shown in
Table~\ref{tab:2}, MVP achieved an ACC of 87.3\%, outperforming S1
(83.6\%) and S2 (85.2\%), and was only 0.3\% lower than S3, while
substantially exceeding the performance of the middle and junior
radiologists. In terms of discrimination ability, MVP achieved AUC of
0.922 (95\% CI, 0.884--0.953), outperforming all middle and junior
participating radiologists, whose AUC ranged from 0.689 (95\% CI,
0.616--0.763) to 0.841 (95\% CI, 0.787--0.886).

In addition, among the senior radiologists, Senior 1 achieved relatively
high sensitivity at 90.3\% but a lower specificity of only 81.9\%,
whereas S3 showed the opposite pattern, with a sensitivity of 65.3\% and
a specificity of 93.4\%. S2 achieved a sensitivity of 73.0\% and a
specificity of 88.4\%. A similar trend was also observed among the
middle and junior radiologists. In comparison, MVP achieved a
sensitivity of 86.5\% and a specificity of 87.4\%, indicating a more
balanced performance in identifying both high-risk and low-risk plaques,
even under class-imbalanced conditions. This finding was further
supported by the balanced accuracy of MVP, which reached 87.0\%. Paired
DeLong tests revealed significant differences between MVP and both
Middle 1 and Middle 2 (both p \textless{} 0.01). The same pattern was
also observed for all Junior radiologists. Supplementary
Material, Figure S13 presents the confusion matrices of MVP and
radiologists with different levels of experience on internal test set.
To further evaluate the model at the patient level, we additionally
report the patient-wise performance of both the model and radiologists
on the internal test set. Supplementary Material Section 6.3 and
Table S8 illustrate MVP performance at patient-level. Furthermore, to
provide a more comprehensive comparison between MVP and the
radiologists, we added a non-inferiority analysis of the AUCs of MVP
relative to the radiologists on the internal test set. This was intended
to present a more complete and rigorous assessment of the relationship
between model performance and radiologist performance for both reviewers
and readers. Supplementary Material Section 6.5 provides the
definition of the non-inferiority analysis, and Table S9
reports the non-inferiority test results between MVP and radiologists
with different levels of experience. The results showed that MVP was
non-inferior to all participating radiologists, supporting its potential
as a reliable diagnostic assistance tool for carotid plaque assessment.

\subsection{Comparison of Radiologists Independent and MVP-assisted Diagnosis on the Internal Test Set}

To evaluate the incremental diagnostic benefit provided by MVP for
radiologists, an AI-assisted reader study involving radiologists with
different levels of experience was conducted, and the results are
presented in Table~\ref{tab:2}. Comparison between radiologists'
independent assessments and MVP-assisted assessments across different
experience levels showed that all radiologists benefited from MVP
assistance. The relative improvement was smaller for senior
radiologists, whereas junior radiologists showed a more pronounced gain.
A possible explanation is that senior radiologists already had
relatively high baseline diagnostic accuracy, leaving less room for
improvement. In contrast, junior radiologists, due to more limited
clinical experience, may have been more inclined to incorporate MVP
suggestions into their decision-making, thereby achieving greater
performance gains.

More importantly, with MVP assistance, all radiologists showed improved
sensitivity, with gains ranging from 1.9\% to 32.7\%. Meanwhile,
specificity decreased only in Senior 2, by 4.0\%, whereas all other
radiologists demonstrated improvements ranging from 4.5\% to 43.8\%.
These findings suggest that AI assistance can stably improve
radiologists' ability to detect high-risk plaques, while also supporting
the identification of stable plaques. We further added paired McNemar
tests to evaluate changes in radiologists' diagnostic performance before
and after MVP assistance. The results showed significant differences for
all junior and middle radiologists, as well as Senior 3, with all p
values \textless{} 0.01. The definitions of the corresponding hypotheses
are provided in Supplementary Material Section 6.1. Figure~\ref{fig:2}
(a), (b), and (c) show the changes in Accuracy, AUC, and Balanced
Accuracy, respectively, for radiologists before and after using MVP on
internal test set. Supplementary Material Figure S12 (b)
presents the AUROC curves of radiologists with different levels of
experience under MVP-assisted diagnosis. Compared with
Supplementary Material Figure S12 (a), which shows
radiologists' independent diagnoses, a consistent improvement in
radiologists' overall performance was observed with AI assistance.

\begin{figure}[!tbp]
\centering
\includegraphics[width=\linewidth,height=.70\textheight,keepaspectratio]{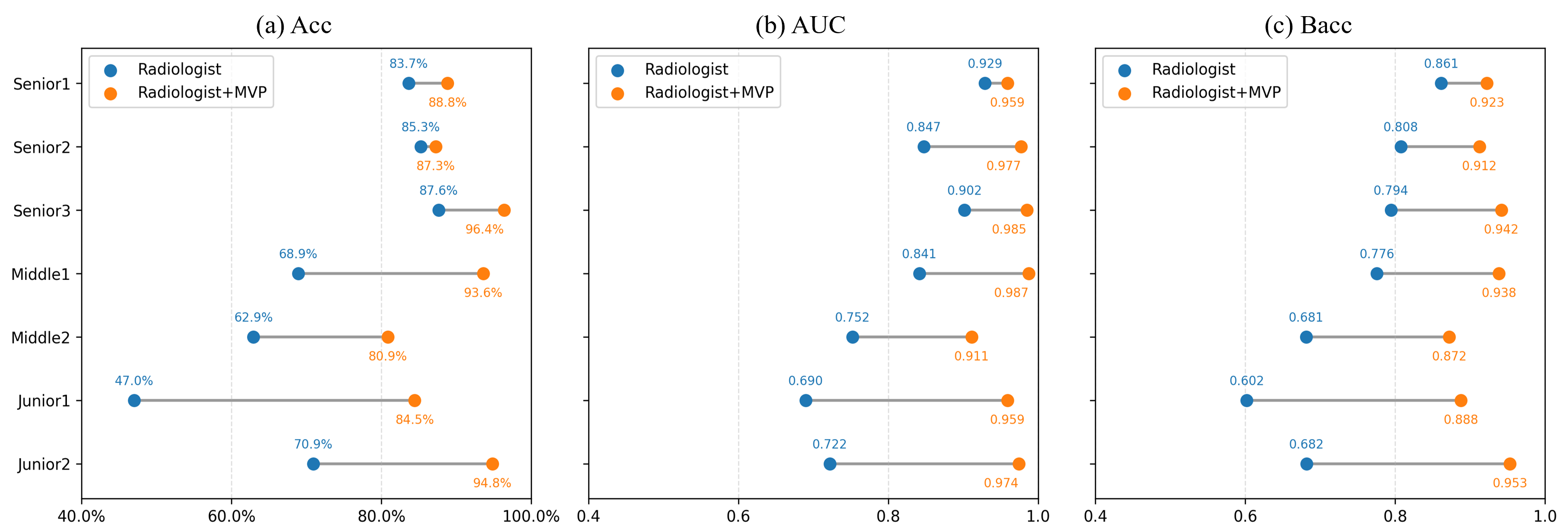}
\caption{Dumbbell plot of radiologists with different levels of experience before and after MVP assistance on internal reader study dataset. (a), (b),
and (c) show the changes in accuracy, AUC, and balanced accuracy, respectively, for six radiologists with varying levels of experience before
and after using MVP for diagnostic assistance.}
\label{fig:2}
\end{figure}

\begin{figure}[!tbp]
\centering
\includegraphics[width=\linewidth,height=.70\textheight,keepaspectratio]{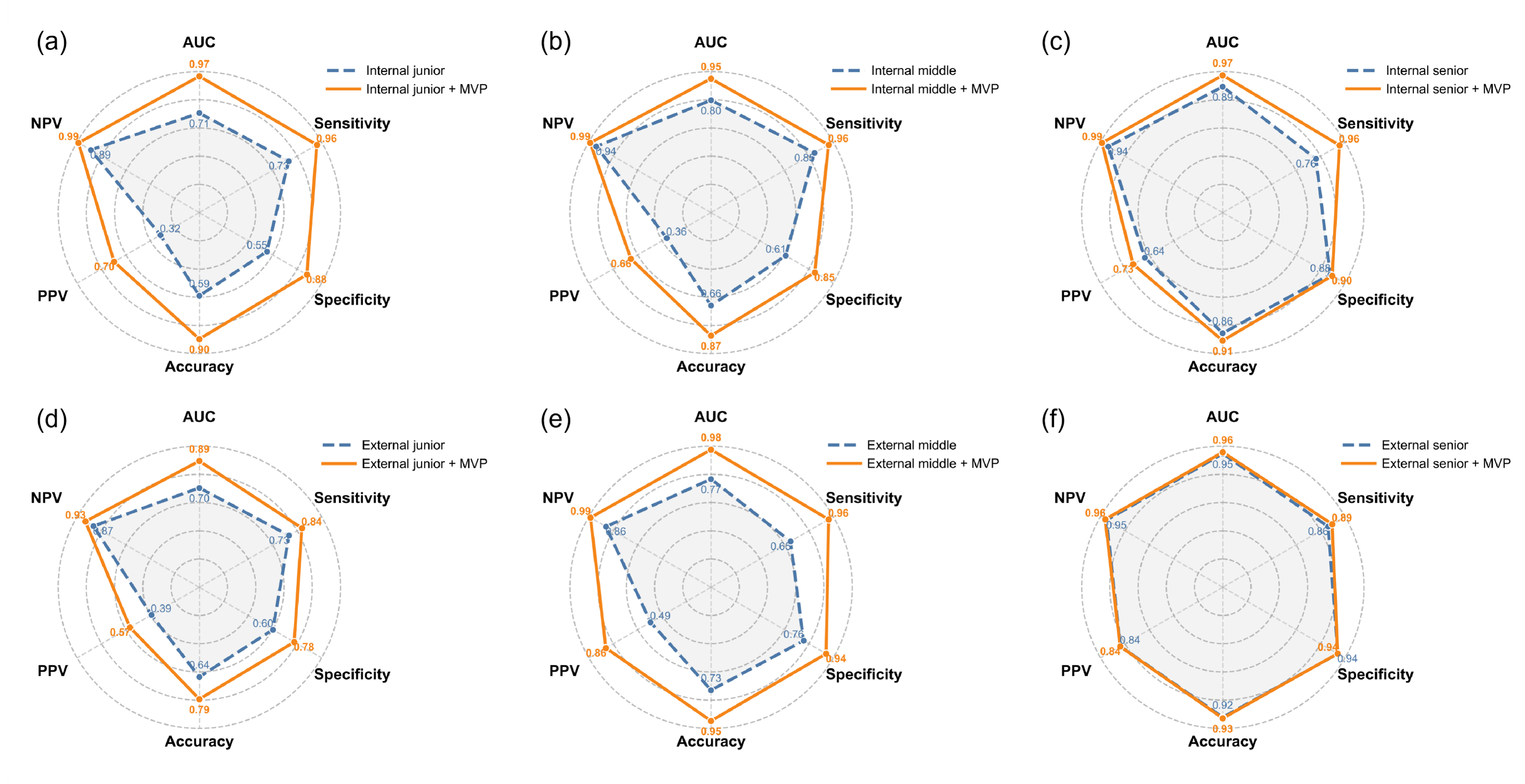}
\caption{Comparative radar plots of radiologists with
different levels of experience before and after MVP assistance on the
internal and external test sets. (a), (b), and (c) represent the average results of two junior, two middle, and three senior
radiologists on the internal test set, respectively. (d), (e), and (f) represent the average results of two junior, two middle, and two senior
radiologists on the external test set, respectively.
}
\label{fig:3}
\end{figure}

Figure~\ref{fig:3} further shows radar plots comparing radiologists'
performance before and after MVP assistance. Panels (a),
(b), and (c) represent the average results of junior,
middle, and senior radiologists on internal test set, respectively. The
results showed that the improvement in average PPV was more pronounced
in junior and middle radiologists, increasing from 0.32 to 0.70 in the
junior group and from 0.36 to 0.66 in the middle group. In contrast, the
most notable gain in senior radiologists was observed in sensitivity,
which increased from 0.76 to 0.96 with MVP assistance. In addition,
under AI assistance, the junior and middle radiologists achieved AUC,
SEN, and NPV values of 0.97, 0.96, and 0.99, and 0.95, 0.96, and 0.99,
respectively, which were comparable to those of the senior radiologists.
These findings indicate the substantial incremental value of MVP in
improving the diagnostic performance of junior and middle radiologists.
Supplementary Material Figure S5(a) and (b)
further present the AUPRC curves of radiologists before and after MVP
assistance, respectively, to evaluate the performance of MVP and
radiologists under class-imbalanced conditions.

\begin{figure}[!tbp]
\centering
\includegraphics[width=\linewidth,height=.58\textheight,keepaspectratio]{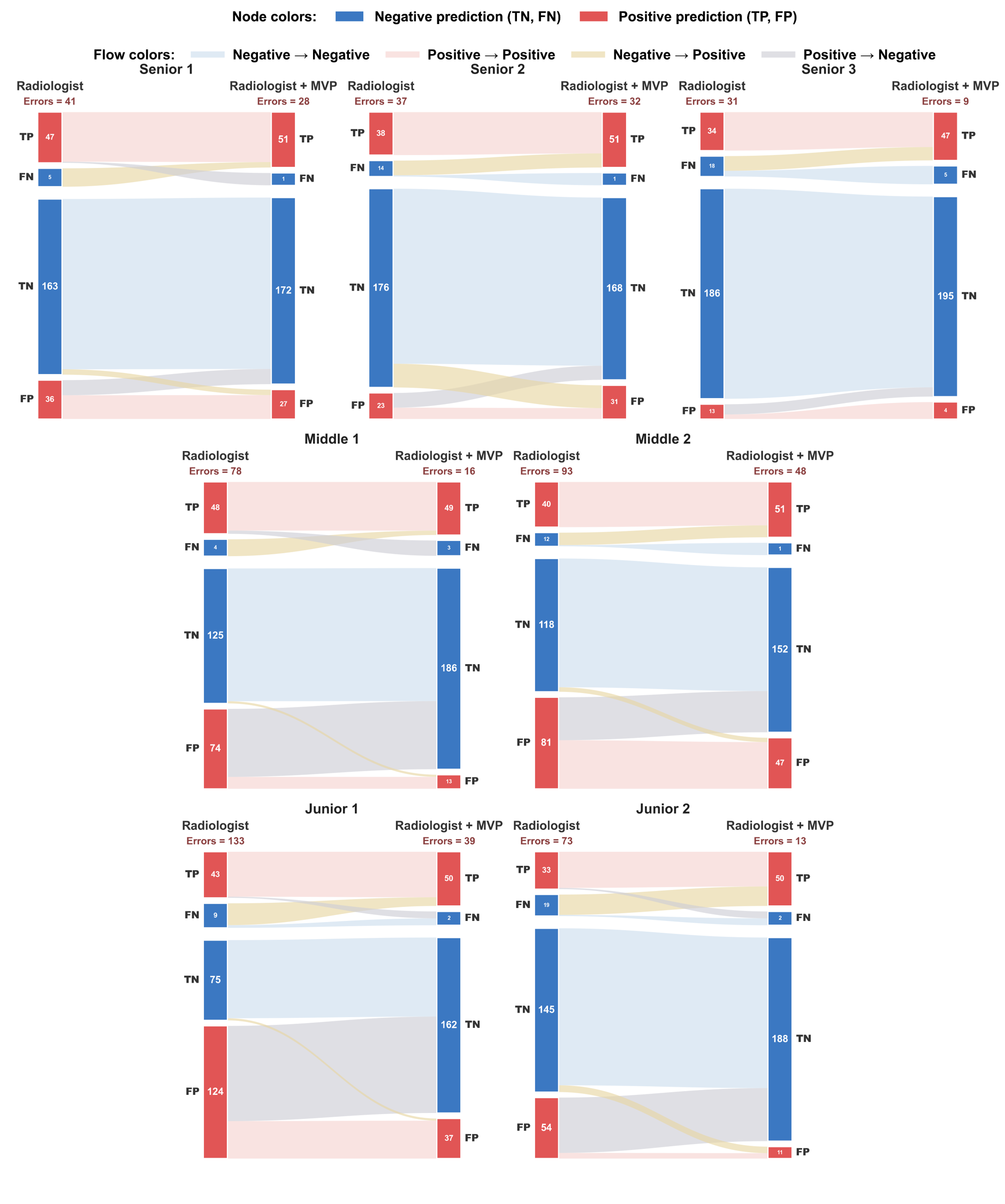}
\caption{Sankey diagrams of independent diagnosis and
MVP-assisted diagnosis for radiologists with different levels of
experience on the internal test set.}
\label{fig:4}
\end{figure}

Figure~\ref{fig:4} illustrates how AI assistance altered radiologists'
diagnostic decisions on the internal test set across different
experience levels. With the ground-truth distribution shown as a
reference, the decision changes after AI assistance were generally
closer to the true class distribution. This effect was particularly
evident for junior and middle radiologists. For instance, the predicted
TP for Junior 1 and Junior 2 changed from 43 to 50 and from 33 to 50,
respectively, both moving closer to the ground-truth. Similar shifts
were also observed for Middle 1 and Middle 2, further supporting the
corrective value of MVP assistance in reader diagnosis.

\begin{figure}[!tbp]
\centering
\includegraphics[width=\linewidth,height=.62\textheight,keepaspectratio]{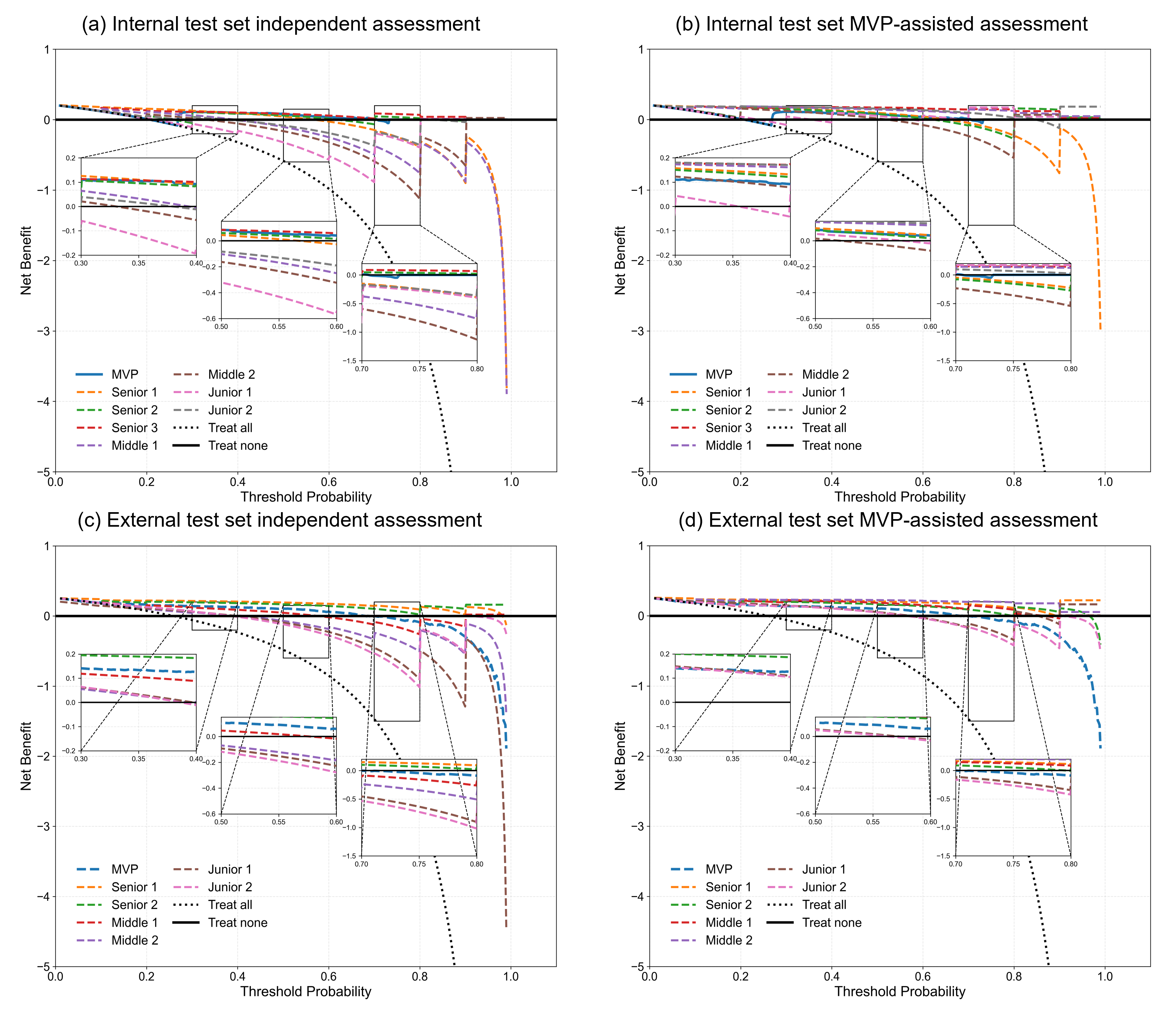}
\caption{Decision curve analysis on the internal and external
test sets. (a) Independent diagnosis on the internal test set; (b)
MVP-assisted diagnosis on the internal test set; (c) Independent
diagnosis on the external test set; (d) MVP-assisted diagnosis on the
external test set.}
\label{fig:5}
\end{figure}

Figure~\ref{fig:5} (a) and (b) present the decision curve analysis (DCA)
for radiologists' independent diagnosis and MVP-assisted diagnosis on
the internal test set, respectively. The results show that MVP achieved
a higher net benefit across a range of clinically relevant threshold
probabilities, supporting its potential clinical utility. In addition,
MVP-assisted diagnosis further increased the net benefit of
radiologists. Clear improvements were observed after AI assistance at
threshold probabilities of 0.35, 0.55, and 0.75, with lower two
threshold radiologists performed above the treat-all strategy,
highlighting the added value of MVP in clinical decision-making.

\subsection{Comparison of MVP and Radiologists on the External Test Set}

To evaluate the generalizability of MVP, we evaluated its performance on
an external multicenter test set, which included 1021 paired carotid US
images from nine independent hospitals. As shown in Table~\ref{tab:3},
MVP achieved an AUC of 0.869 (95\% CI: 0.818--0.916), with a sensitivity
of 83.3\%, specificity of 84.3\%, and accuracy of 84.2\%. In addition, a
reader study test set was constructed from the external test set,
including 257 randomly selected low-risk cases and all 90 high-risk
cases, yielding a total of 347 paired plaque images for comparison
between MVP and radiologists. Supplementary Material Table S13
presents the distribution of low-risk and high-risk cases from each
center in the external reader study set. Two junior, two middle, and two
senior radiologists were included in the reader study to compare with
MVP and further validate its value in MVP-assisted diagnosis on the
external test set. In the external reader study test set, MVP achieved
an AUC of 0.862 (95\% CI, 0.808--0.911), with accuracy of 83.3\%,
sensitivity of 83.3\%, and specificity of 83.3\%. The middle
radiologists achieved accuracy of 78.6\% and 67.1\%, AUCs of 0.816 and
0.717, sensitivities of 66.6\% and 63.3\%, and specificities of 82.8\%
and 68.4\%, respectively. The junior radiologists showed lower overall
performance, with accuracy of 64.8\% and 62.2\%, AUCs of 0.686 and
0.722, sensitivities of 68.8\% and 77.7\%, and specificities of 63.4\%
and 56.8\%, respectively. Overall, these results indicate that MVP
achieved superior diagnostic performance compared with all middle and
junior radiologists on the external reader study task.
Supplementary Material Table S6 and S7 further demonstrate the
performance of MVP across different devices and external centers.

\begin{table}[!htbp]
\centering
\captionsetup{width=\linewidth}
\caption{Performance of MVP and radiologists on external
testing sets (95\% CI).}\label{tab:3}
\begingroup
\fontsize{8}{9}\selectfont
\setlength{\parskip}{0pt}
\setlength{\tabcolsep}{1.5pt}
\renewcommand{\arraystretch}{1.0}
\newcommand{\metric}[2]{\shortstack[c]{#1\\[-1pt]{\fontsize{7}{8}\selectfont (#2)}}}
\begin{tabular*}{\linewidth}{@{\extracolsep{\fill}}l*{9}{c}@{}}
\toprule
 & ACC$\uparrow$ & SEN$\uparrow$ & SPE$\uparrow$ & AUC$\uparrow$ & BACC$\uparrow$ & PPV$\uparrow$ & NPV$\uparrow$ & P1\textsuperscript{\#} & P2\textsuperscript{*} \\
\midrule

\textbf{MVP\textsuperscript{\ensuremath{\dagger}}} & \metric{84.2}{81.9-86.5} & \metric{83.3}{75.8-91.2} & \metric{84.3}{81.8-86.6} & \metric{0.869}{0.818-0.916} & \metric{83.8}{79.9-87.9} & \metric{33.9}{27.9-40.2} & \metric{98.1}{97.1-99.0} & / & / \\[2pt]
\textbf{MVP\textsuperscript{\ensuremath{\ddagger}}} & \metric{83.3}{79.5-87.0} & \metric{83.3}{75.5-90.3} & \metric{83.3}{78.3-87.6} & \metric{0.862}{0.808-0.911} & \metric{83.3}{79.0-87.6} & \metric{63.6}{55.0-72.3} & \metric{93.4}{90.1-96.3} & / & / \\[2pt]
\textbf{S1} & \metric{93.3}{90.5-95.7} & \metric{88.8}{81.8-94.9} & \metric{94.9}{91.9-97.4} & \metric{0.970}{0.948-0.987} & \metric{91.9}{88.2-95.2} & \metric{86.0}{78.2-92.4} & \metric{96.0}{93.5-98.3} & \textless0.01 & \multirow{2}{*}{0.49} \\[2pt]
\textbf{S1+MVP} & \metric{94.8}{92.5-97.1} & \metric{92.2}{86.3-97.7} & \metric{95.7}{93.2-98.1} & \metric{0.991}{0.985-0.997} & \metric{93.9}{90.5-96.7} & \metric{88.3}{81.3-94.4} & \metric{97.2}{95.0-99.2} & \textless0.01 &  \\[2pt]
\textbf{S2} & \metric{90.7}{87.9-93.7} & \metric{83.3}{75.3-90.8} & \metric{93.3}{90.2-96.1} & \metric{0.921}{0.883-0.958} & \metric{88.3}{84.1-92.3} & \metric{81.5}{73.7-88.5} & \metric{94.1}{91.0-96.8} & 0.058 & \multirow{2}{*}{1.00} \\[2pt]
\textbf{S2+MVP} & \metric{90.7}{87.6-93.7} & \metric{86.6}{79.2-93.0} & \metric{92.2}{89.0-95.3} & \metric{0.922}{0.882-0.956} & \metric{89.4}{85.3-93.1} & \metric{79.5}{71.7-87.3} & \metric{95.1}{92.4-97.6} & \textless0.05 &  \\[2pt]
\textbf{M1} & \metric{78.6}{74.4-83.0} & \metric{66.6}{56.6-76.5} & \metric{82.8}{78.0-87.3} & \metric{0.816}{0.770-0.861} & \metric{74.7}{69.2-80.3} & \metric{57.6}{47.8-67.0} & \metric{87.6}{83.2-91.6} & 0.16 & \multirow{2}{*}{\textless0.01} \\[2pt]
\textbf{M1+MVP} & \metric{92.8}{90.2-95.4} & \metric{98.8}{96.4-100} & \metric{90.6}{87.1-94.0} & \metric{0.966}{0.947-0.983} & \metric{94.7}{92.6-96.8} & \metric{78.7}{70.9-85.7} & \metric{99.5}{98.7-100} & \textless0.01 &  \\[2pt]
\textbf{M2} & \metric{67.1}{62.2-71.8} & \metric{63.3}{53.3-74.2} & \metric{68.4}{63.1-73.9} & \metric{0.717}{0.659-0.775} & \metric{65.9}{59.9-71.7} & \metric{41.3}{33.3-49.6} & \metric{84.2}{79.2-88.9} & \textless0.01 & \multirow{2}{*}{\textless0.01} \\[2pt]
\textbf{M2+MVP} & \metric{96.5}{94.5-98.3} & \metric{93.3}{87.9-97.9} & \metric{97.6}{95.8-99.2} & \metric{0.983}{0.968-0.996} & \metric{95.5}{92.7-98.0} & \metric{93.3}{87.5-97.9} & \metric{97.6}{95.8-99.2} & \textless0.01 &  \\[2pt]
\emph{\textbf{J1}} & \metric{64.8}{59.9-69.5} & \metric{68.8}{58.7-78.3} & \metric{63.4}{57.6-68.7} & \metric{0.686}{0.608-0.759} & \metric{66.1}{60.2-71.7} & \metric{39.7}{32.1-47.6} & \metric{85.3}{80.2-89.9} & \textless0.01 & \multirow{2}{*}{\textless0.01} \\[2pt]
\textbf{J1+MVP} & \metric{79.5}{75.2-83.6} & \metric{84.4}{76.9-91.5} & \metric{77.8}{72.6-82.9} & \metric{0.933}{0.901-0.963} & \metric{81.1}{76.6-85.7} & \metric{57.1}{48.6-66.0} & \metric{93.4}{89.9-96.5} & \textless0.05 &  \\[2pt]
\textbf{J2} & \metric{62.2}{57.3-67.1} & \metric{77.7}{67.5-86.2} & \metric{56.8}{50.8-62.7} & \metric{0.722}{0.661-0.780} & \metric{67.2}{61.8-72.3} & \metric{38.6}{31.6-45.8} & \metric{87.9}{82.4-92.6} & \textless0.01 & \multirow{2}{*}{\textless0.01} \\[2pt]
\textbf{J2+MVP} & \metric{78.9}{74.6-83.0} & \metric{83.3}{75.3-90.6} & \metric{77.4}{72.4-82.6} & \metric{0.855}{0.811-0.897} & \metric{80.3}{75.6-84.5} & \metric{56.3}{48.4-64.6} & \metric{92.9}{89.2-96.2} & 0.84 &  \\[2pt]
\bottomrule
\end{tabular*}\par\vspace{3pt}
\noindent\begin{minipage}{\linewidth}\footnotesize\raggedright\itshape
\#: P-value of DeLong pair test between MVP and Radiologist; *:
P-value of McNemar pair test between Radiologist and
MVP-assisted;

\ensuremath{\dagger}: performance on 1,021-case external test set;
\ensuremath{\ddagger}: performance on 347-case external reader study test
set. All radiologist and radiologist + MVP results were obtained from
the 347-case reader study dataset. ACC, accuracy; SEN, sensitivity; SPE,
specificity; AUC, area under the receiver operating characteristic
curve; BACC, balanced accuracy; PPV, positive predictive value; NPV,
negative predictive value; S1-S2, Senior radiologists 1-2; M1-M2, Middle
radiologists 1-2; J1-J2, Junior radiologists 1-2.
\end{minipage}\par
\endgroup
\end{table}

\subsection{Comparison of Radiologists Independence and MVP-assisted Diagnosis on the External Test Set}

On the external test set, the benefit of AI assistance varied across
radiologists with different levels of experience. More substantial
improvements were observed in the middle and junior radiologists. For
the middle radiologists, Middle 1 improved from accuracy of 78.6\% to
92.8\%, with the AUC increasing from 0.816 to 0.966, while Middle 2
improved from 67.1\% to 96.5\% in accuracy and from 0.717 to 0.983 in
AUC. Similarly, among the junior radiologists, Junior 1 improved from
accuracy of 64.8\% to 79.5\%, with the AUC increasing from 0.686 to
0.933, and Junior 2 improved from 62.2\% to 78.9\% in ACC and from 0.722
to 0.855 in AUC. Among senior radiologists, the performance gain after
AI assistance was relatively limited. Senior 1 improved from an ACC of
93.3\% to 94.8\%, with the AUC increasing from 0.970 to 0.991, while
Senior 2 maintained the same ACC of 90.7\% and showed a marginal AUC
increase from 0.921 to 0.922.

A similar pattern was observed for sensitivity, specificity, and
balanced accuracy. For Middle 1, sensitivity increased from 66.6\% to
98.8\%, specificity from 82.8\% to 90.6\%, and BACC from 74.7\% to
94.7\%. For Middle 2, the corresponding values improved from 63.3\% to
93.3\%, from 68.4\% to 97.6\%, and from 65.9\% to 95.5\%, respectively.
Among the junior radiologists, Junior 1 improved from 68.8\% to 84.4\%
in sensitivity, from 63.4\% to 77.8\% in specificity, and from 66.1\% to
81.1\% in BACC, while Junior 2 improved from 77.7\% to 83.3\%, from
56.8\% to 77.4\%, and from 67.2\% to 80.3\%, respectively. In addition,
PPV and NPV also increased after AI assistance in nearly all cases, with
particularly marked gains in the middle group. These findings indicate
that MVP provided substantial performance improvements for middle and
junior radiologists, highlighting its value in narrowing the
experience-related gap in diagnostic performance.

Supplementary Material Figure S12 (c) and (d) illustrate the
changes in the AUROC curves of radiologists with different levels of
experience before and after MVP-assisted diagnosis. Figure~\ref{fig:3}
(d), (e), and (f) show the average performance of junior-,
middle-, and senior-radiologist groups on the external test set.
Compared with independent diagnosis, MVP assistance led to an overall
improvement in diagnostic performance for junior and middle
radiologists. In contrast, for the senior radiologists, the main benefit
of MVP assistance was an increase in sensitivity, which improved from
0.86 to 0.89. This finding further demonstrates the added value of the
model in assisting diagnosis on the external test set. Figure~\ref{fig:5}
illustrates the changes in the DCA curves of radiologists before and
after MVP assistance. Supplementary Material Figure S5(c) and
(d) further show the AUPRC curves before and after MVP-assisted
diagnosis, respectively, and Supplementary Material
Figure S6-S7 presents the confusion matrices and Sankey diagrams on the
external reader study subset.

\subsection{Comparison of MVP and Framingham Cardiovascular Risk Score}

To compare our method with a traditional clinical risk prediction
approach, an additional independent cohort of 200 patients was collected
from the internal hospital center, with paired clinical information and
plaque ultrasound images available for each case. These patients were
not included in the previous training, validation, or internal testing
cohorts. The performance of the Framingham Cardiovascular Risk Score
(FRS) was then compared with that of our MVP model. Following the
scoring strategy described by D'Agostino et al.\cite{ref35},
based on the well-known Framingham Heart Study, each case was assigned a
Framingham 10-year risk score ranging from 1\% to 30\%. For quantitative
evaluation, the risk scores were normalized to the 0--1 range. Nine
thresholds from 0.1 to 0.9 were then applied to dichotomize the
normalized FRS into low-risk and high-risk categories, and the
corresponding performance metrics were calculated. As shown in
Table~\ref{tab:4}, although FRS achieved a reasonable discrimination
ability, with an AUC of 0.908, its classification performance varied
substantially across thresholds, indicating a clear trade-off between
sensitivity and specificity. As the threshold increased from 0.1 to 0.9,
ACC increased from 0.260 to 0.870, whereas sensitivity decreased from
1.000 to 0.829 and specificity increased from 0.069 to 0.881. Even at
its best-performing threshold, FRS remained inferior to MVP, which
achieved consistently higher ACC of 0.925, AUC of 0.976, BACC of 0.916,
and F1 score of 0.727. These results indicate that MVP provides more
robust and balanced risk stratification than the traditional Framingham
risk score.

\begin{table}[!htbp]
\centering
\captionsetup{width=\linewidth}
\caption{Comparison between the MVP and Framingham
cardiovascular risk score with different thresholds.}\label{tab:4}
\begingroup
\small
\setlength{\tabcolsep}{3pt}
\begin{tabular}{@{}
  >{\raggedright\arraybackslash}p{(\linewidth - 16\tabcolsep) * \real{0.1595}}
  >{\raggedright\arraybackslash}p{(\linewidth - 16\tabcolsep) * \real{0.1051}}
  >{\raggedright\arraybackslash}p{(\linewidth - 16\tabcolsep) * \real{0.1051}}
  >{\raggedright\arraybackslash}p{(\linewidth - 16\tabcolsep) * \real{0.1050}}
  >{\raggedright\arraybackslash}p{(\linewidth - 16\tabcolsep) * \real{0.1050}}
  >{\raggedright\arraybackslash}p{(\linewidth - 16\tabcolsep) * \real{0.1050}}
  >{\raggedright\arraybackslash}p{(\linewidth - 16\tabcolsep) * \real{0.1050}}
  >{\raggedright\arraybackslash}p{(\linewidth - 16\tabcolsep) * \real{0.1053}}
  >{\raggedright\arraybackslash}p{(\linewidth - 16\tabcolsep) * \real{0.1048}}@{}}

\toprule\noalign{}
\begin{minipage}[b]{\linewidth}\raggedright
\end{minipage} & \begin{minipage}[b]{\linewidth}\raggedright
ACC\ensuremath{\uparrow}
\end{minipage} & \begin{minipage}[b]{\linewidth}\raggedright
SEN\ensuremath{\uparrow}
\end{minipage} & \begin{minipage}[b]{\linewidth}\raggedright
SPE\ensuremath{\uparrow}
\end{minipage} & \begin{minipage}[b]{\linewidth}\raggedright
AUC\ensuremath{\uparrow}
\end{minipage} & \begin{minipage}[b]{\linewidth}\raggedright
BACC\ensuremath{\uparrow}
\end{minipage} & \begin{minipage}[b]{\linewidth}\raggedright
PPV\ensuremath{\uparrow}
\end{minipage} & \begin{minipage}[b]{\linewidth}\raggedright
NPV\ensuremath{\uparrow}
\end{minipage} & \begin{minipage}[b]{\linewidth}\raggedright
F1\ensuremath{\uparrow}
\end{minipage} \\
\midrule\noalign{}
MVP & \textbf{0.925} & \textbf{0.902} & \textbf{0.930} & \textbf{0.976}
& \textbf{0.916} & \textbf{0.770} & \textbf{0.973} & \textbf{0.727} \\
FRS (Th=0.1) & 0.260 & 1.000 & 0.069 & 0.908 & 0.535 & 0.217 & 1.000 &
0.357 \\
FRS (Th=0.2) & 0.405 & 0.976 & 0.258 & 0.908 & 0.617 & 0.253 & 0.976 &
0.402 \\
FRS (Th=0.3) & 0.550 & 0.976 & 0.440 & 0.908 & 0.708 & 0.310 & 0.986 &
0.471 \\
FRS (Th=0.4) & 0.635 & 0.976 & 0.547 & 0.908 & 0.761 & 0.357 & 0.989 &
0.523 \\
FRS (Th=0.5) & 0.665 & 0.951 & 0.591 & 0.908 & 0.771 & 0.375 & 0.979 &
0.538 \\
FRS (Th=0.6) & 0.745 & 0.927 & 0.698 & 0.908 & 0.812 & 0.442 & 0.974 &
0.598 \\
FRS (Th=0.7) & 0.785 & 0.927 & 0.748 & 0.908 & 0.838 & 0.487 & 0.975 &
0.639 \\
FRS (Th=0.8) & 0.825 & 0.878 & 0.811 & 0.908 & 0.845 & 0.545 & 0.963 &
0.673 \\
FRS (Th=0.9) & 0.870 & 0.829 & 0.881 & 0.908 & 0.855 & 0.642 & 0.952 &
0.723 \\
\bottomrule
\end{tabular}\par\vspace{3pt}
\noindent\begin{minipage}{\linewidth}\footnotesize\raggedright\itshape
FRS, Framingham risk score; ACC, accuracy; SEN, sensitivity; SPE,
specificity; AUC, area under the receiver operating characteristic
curve; BACC, balanced accuracy; PPV, positive predictive value; NPV,
negative predictive value.
\end{minipage}\par
\endgroup
\end{table}

\FloatBarrier
\section{Discussion}

This study demonstrated the advantage of MVP compared with single-view
approaches in carotid plaque vulnerability assessment. MVP achieved an
AUC of 0.922, sensitivity of 86.5\%, and specificity of 87.4\% on the
internal dataset and maintained robust performance on the external
dataset. These results indicate that MVP achieved diagnostic comparable
to senior radiologists and superior to junior and middle radiologists.
The CAM analysis confirming that multi-view integration enabled more
accurate focus on plaque regions compared with single-view models.
Moreover, our method was developed using a large multi-center dataset
and demonstrated robustness and generalizability across internal and
external datasets, enhancing its reliability as a clinical diagnostic
aid for carotid plaque risk assessment. Importantly, CAM visualization
confirmed that single-view models struggled to localize plaques, whereas
MVP effectively integrated longitudinal and transverse information and
captured complementary features. By consistently confirming plaque
vulnerability across multiple views, diagnostic confidence is enhanced
and the likelihood of missed diagnoses is reduced. The incorporation of
this multi-view strategy thus provides a decision-making paradigm more
aligned with real-world clinical practice, underscoring the potential
value of MVP in improving plaque risk stratification and supporting
radiologists in challenging diagnostic scenarios.

In the comparison between radiologists' independent diagnosis and
MVP-assisted diagnosis, MVP improved the diagnostic performance of
junior and middle radiologists. As illustrated by the radar plots in
Figure~\ref{fig:3}, on the internal dataset, the performance of junior
and middle radiologists under MVP assistance approached senior
radiologists. Senior radiologists also showed modest improvement with
MVP assistance, particularly in sensitivity, which increased from 0.76
to 0.96. These findings support the potential of MVP to serve as an
auxiliary tool for radiologists, particularly those with less
experience, to improve their diagnostic performance in carotid plaque
assessment. On the external test set, MVP still provided clear benefits
for junior and middle radiologists, whereas the gain for senior
radiologists was more limited, with sensitivity increasing only from
0.86 to 0.89. These findings suggest that the effectiveness of
AI-assisted diagnosis is influenced by the performance of the MVP model.
Comparison of the junior radiologists across the internal and external
datasets in Figure~\ref{fig:3} showed that when AI performance declined,
the improvement brought by MVP assistance was also reduced. In contrast,
middle radiologists still exhibited relatively substantial improvement,
suggesting that they may have greater diagnostic autonomy and are better
able to integrate their own expertise with MVP suggestions, rather than
relying excessively on MVP as junior radiologists. For senior
radiologists, the incremental benefit of MVP on the external test set
was more limited.

This study also has several limitations. First, despite diverse
strategies used to address data imbalance, repeated sampling of the
minority class may lead to overfitting to specific vulnerable plaque
samples, reducing the model's ability to recognize rare types of
vulnerable plaques. Second, relying solely on B-mode US for assessment,
the study did not incorporate complementary modalities (e.g.,
contrast-enhanced US) that could capture features like intraplaque
neovascularization, limiting comprehensive plaque characterization.
Third, reader study mapping scores mainly reflect how confident a
radiologist was in a binary decision, rather than the radiologist's
direct assessment of how likely the plaque was to be high-risk, this may
also affect the interpretation of the reader ROC and PR curves,
including the corresponding AUC values. Fourth, all ten hospitals are in
China. Performance on Western or other populations with different
atherosclerotic phenotypes is unknown. Finally, because the reference
standard was based on radiologist consensus rather than pathology or
longitudinal clinical outcomes, the incremental prognostic value of the
model beyond current clinical assessment based on stenosis severity and
symptom status could not be determined.

We believe that incorporating fine-grained plaque segmentation results
can further improve the classification performance. This is because
plaque classification is primarily based on characteristics such as
echogenicity, boundary morphology, and structural integrity. With
accurate segmentation, these features can be quantitatively represented.
For example, the echogenicity can be quantified by calculating the mean
and variance of pixel intensities within the segmented plaque
region---hypoechoic plaques typically have lower mean intensity,
hyperechoic plaques have higher mean intensity, and heterogeneous
plaques tend to exhibit larger variance. In addition, precise
segmentation boundaries can help capture morphological features such as
plaque ulceration or rupture. The quantitative representation of these
characteristics is expected to enable the model to better distinguish
between different plaque subtypes, thereby improving diagnostic accuracy
and potentially achieving more precise subtype-level classification.

In future work, a feasible direction would be to incorporate
segmentation results, quantitative texture and grayscale features, and
clinical information into a multimodal framework to develop a more
accurate diagnostic model. In addition, future studies will focus on
prospective outcome validation, pathology-correlated analysis where
feasible, and the integration of multimodal imaging and clinical
variables to further improve clinical utility. Efforts will also be made
to build cross-regional and cross-ethnic datasets to further investigate
the performance and generalizability of the model in broader
populations.

In conclusion, this study demonstrates the potential of MVP as a
promising approach for carotid plaque risk assessment in US. By
integrating complementary information from multiple views, the proposed
model not only outperformed single-view methods in quantitative metrics
but also achieved a performance level comparable to senior radiologists.
Furthermore, the comparison between radiologists' independent and
AI-assisted diagnosis highlighted the potential of MVP to enhance the
diagnostic accuracy of junior and middle radiologists. These results
suggest that MVP has the potential to become a computer-aided diagnosis
system, enhancing both diagnostic efficiency and accuracy in clinical
applications.

\section{Methods}

\subsection{Study Design and Overview}

\begin{figure}[!tbp]
\centering
\includegraphics[width=\linewidth,height=.55\textheight,keepaspectratio]{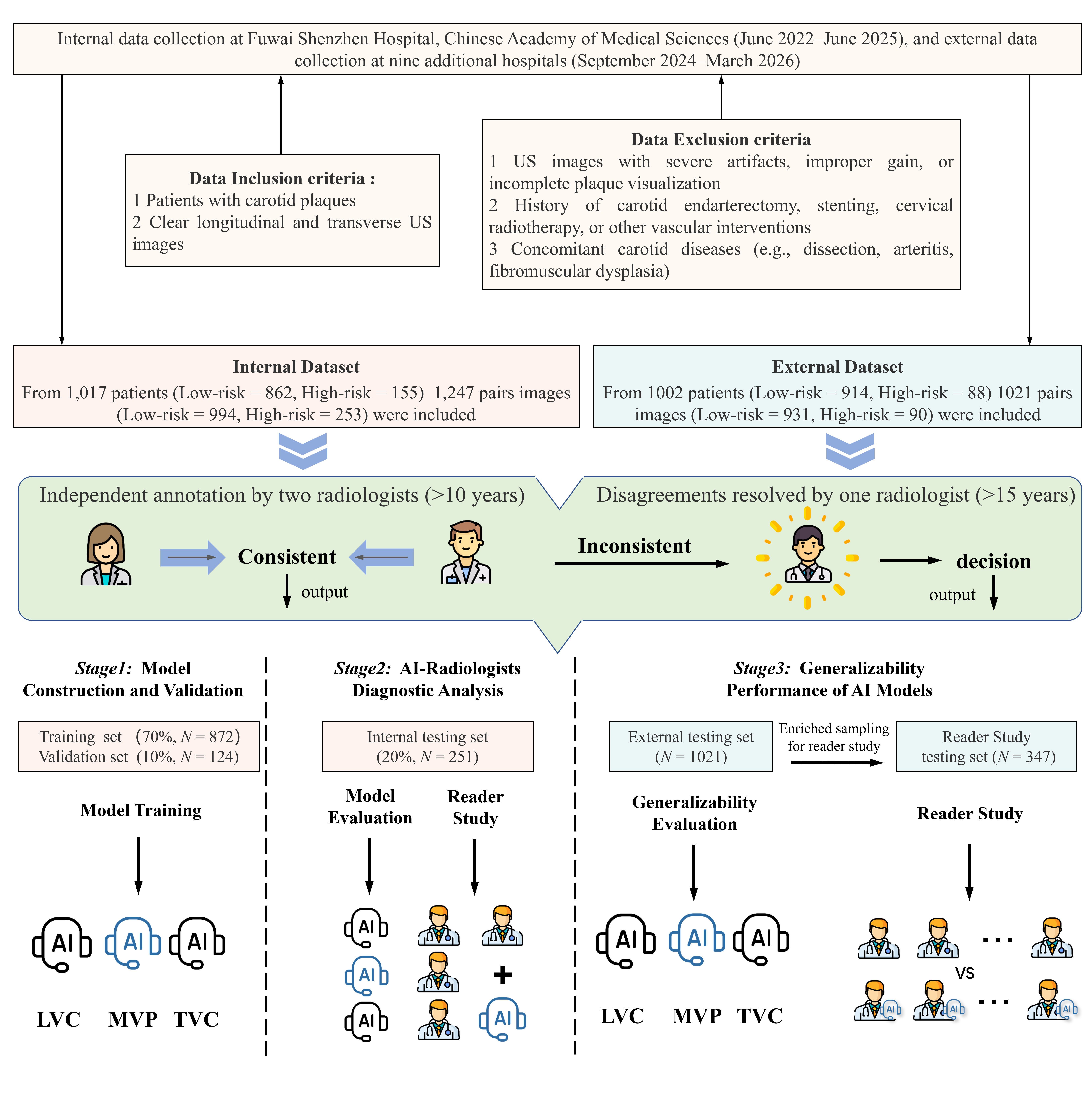}
\caption{Overall experimental design workflow. LVC:
Longitudinal-View Classification model, TVC: Transverse-View
Classification model, MVP: Multi-View Plaque classification model.}
\label{fig:6}
\end{figure}

An overview of the study design and datasets is presented in
Figure~\ref{fig:6}. This study collected adult carotid B-mode US images
from ten hospitals in China. The dataset from the primary center, Fuwai
Shenzhen Hospital, Chinese Academy of Medical Sciences, was divided into
training, validation, and internal testing sets for model development
and evaluation. Data from nine additional hospitals were used as an
external testing set to assess the model's generalizability. Each of the
seven experts independently interpreted the test images under
standardized conditions to ensure a fair comparison. Besides data
collection, the study design was divided into three parts. In stage 1,
the training and validation datasets from the major center were used to
construct the AI models (MVP and two single-view models). In stage 2,
two single-view AI models and seven radiologists with varying
experience, including two junior radiologists (\textless3 years of
experience), two middle radiologists (3--5 years of experience), and
three senior radiologists (5--10 years of experience), were compared
with MVP to evaluate its clinical potential. AI-assisted diagnosis by
radiologists with different experience was assessed to determine the
incremental value of MVP. In stage 3, an external dataset collected from
nine independent hospitals was used to validate the model's
generalizability. Six radiologists with different levels of experience
were included, and the same experiments as those in the internal test
were conducted.

This study adhered to the principles of the Declaration of Helsinki. The
internal dataset was retrospectively collected, whereas the external
multi-center dataset was prospectively collected. This study was
conducted using two cohorts with separate ethics approvals. The internal
dataset from Fuwai Shenzhen Hospital, Chinese Academy of Medical
Sciences was retrospectively collected and approved by the Ethics
Committee of Fuwai Shenzhen Hospital, Chinese Academy of Medical
Sciences (Ethics Approval No. SP2023135 (01)); the requirement for
informed consent was waived. The external multi-center dataset was
prospectively collected under a Yunnan Provincial Major Science and
Technology Program in the Field of Biomedicine and approved by the
Ethics Committee of the Affiliated Hospital of Yunnan University (Ethics
Approval No. 2024241); informed consent was obtained from all
participants at each participating center.

\subsection{Data Collection and Ground Truth}

As shown in Figure~\ref{fig:6}. The internal dataset was collected
between June 2022 and June 2025 at Fuwai Shenzhen Hospital, Chinese
Academy of Medical Sciences. External validation datasets were
prospectively collected between September 2024 and March 2026 from nine
additional hospitals (Affiliated Hospital of Yunnan University, Mojiang
Hani Autonomous County People's Hospital, Hekou Yao Autonomous County
People's Hospital, The Fifth Affiliated Hospital of Kunming Medical
University, Dehong Prefecture People's Hospital, The Third People's
Hospital of Yunnan Province, Tengchong People's Hospital, Songming
County People's Hospital, and Xiangyang Central Hospital, Hubei
University of Arts and Science). After rigorous quality control,
inclusion, and exclusion criteria, a total of 2,268 image pairs from
2,019 participants were included. As individual patients may present
with multiple plaques, the patient-level classification was determined
by the highest-risk plaque. All images were subsequently partitioned
into training (n=872), validation (n=124), internal testing (n=251), and
external testing sets (n=1,021) for model development and evaluation.
Only B-mode images were used throughout the study, and no Doppler,
contrast-enhanced ultrasound, elastography, overlays, or metadata were
included, ensuring that no modality or site-related information was
leaked. We additionally provide STARD-style flow diagrams for both
internal and external cohorts, detailed information is shown in
Figure~\ref{fig:7}. US images were acquired using various systems, as
detailed in Supplementary Material Table S2. In
addition, Section 2.4 of the Supplementary Material
provides the numbers of patients and plaques, the prevalence of
high-risk plaques, and the imaging devices used for the training,
validation, internal test, and external test cohorts at each
participating center. Further details are provided in
Supplementary Material Table S3.

\begin{figure}[!tbp]
\centering
\includegraphics[width=\linewidth,height=.70\textheight,keepaspectratio]{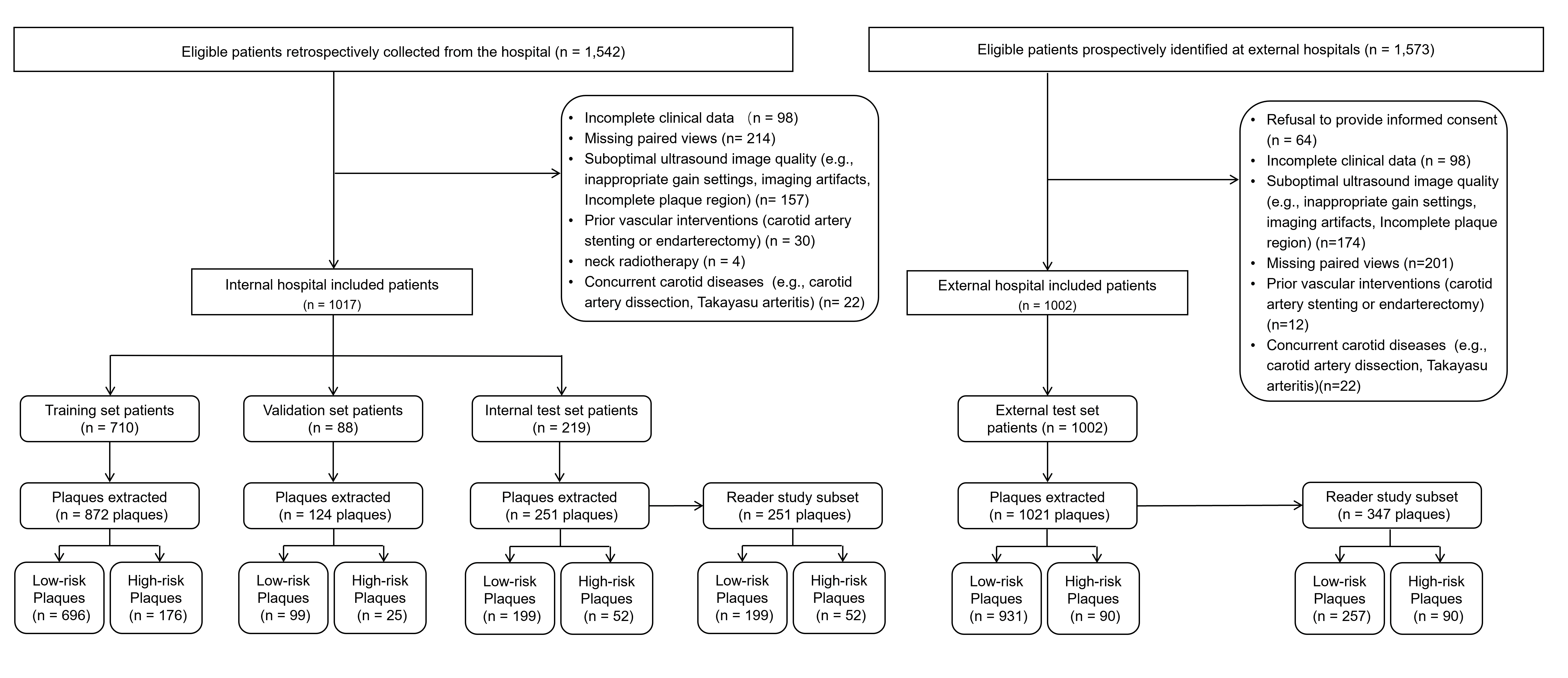}
\caption{STARD-style flow diagrams. After inclusion and exclusion, the internal dataset was divided into training, validation, and internal test sets,
while all external datasets were assigned to the external test set.}
\label{fig:7}
\end{figure}

Inclusion criteria were defined as patients with carotid plaque who had
complete and clear longitudinal and transverse US images. Exclusion
criteria included US images with severe artifacts, inappropriate gain
adjustment, or incomplete plaque regions; a history of carotid
endarterectomy, carotid artery stenting, or other carotid vascular
interventions; a history of neck radiotherapy involving the carotid
arterial territory; and concomitant carotid diseases such as dissection,
arteritis, or fibromuscular dysplasia. Further details of the inclusion
and exclusion criteria are presented in Figure~\ref{fig:7}.

\subsection{Reference Standard and Reader Study Design}

Plaque risk was defined according to standardized international
guidelines, prior validation studies, and expert consensus for carotid
US imaging,\cite{ref8,ref9,ref35,ref36,ref37,ref38,ref39,ref40} reflecting a constellation of
pathological features including ruptured fibrous cap, juxtaluminal black
area, intraluminal thrombus, and ulceration. A plaque was categorized as
high-risk if it exhibited any of the above features. More details on the
reference standard are provided in Supplementary Material,
Section 6.8. The diagnostic ground truth was established through a
blinded consensus process involving two senior radiologists with over 10
years of experience. During the annotation process, the independent
assessments of the two radiologists achieved a Cohen's kappa of 0.862.
Any discrepancies were subsequently adjudicated by a third radiologist
with more than 15 years of experience to establish the final consensus.

In this study, seven radiologists with different levels of experience
were included in the internal reader study, and six radiologists were
included in the external reader study. For both datasets, a two-stage
reader study was conducted with a 15-day washout period between stages.
In the first stage, radiologists performed independent diagnosis,
whereas in the second stage, diagnosis was performed with MVP
assistance. Radiologists were asked to provide both binary decisions
(low risk vs. high risk) and confidence scores on a 5-point Likert-type
scale (0--4, from not confident to highly confident). To enable
quantitative analysis (e.g., ROC and PR curves), these ordinal
confidence scores were mapped to pseudo-probability values in the range
of 0--1. Specifically, for low-risk predictions, confidence levels 0--4
were mapped to 0.4, 0.3, 0.2, 0.1, and 0.0, respectively, while for
high-risk predictions, confidence levels 0--4 were mapped to 0.6, 0.7,
0.8, 0.9, and 1.0. All statistical analyses in the revised manuscript
are based on this updated reader study protocol. The study was conducted
under a strictly blinded setting, where all information related to
acquisition site, disease prevalence, and clinical metadata was removed.
For each case, radiologists were presented with paired longitudinal and
transverse B-mode ultrasound images. Radiologists evaluated fixed images
and were not allowed to adjust imaging parameters. The reading order was
randomly assigned for each radiologist to minimize potential ordering
effects. None of the participating radiologists were involved in the
ground-truth adjudication, thereby avoiding incorporation bias.
Supplementary Material Figure S4 provides a visualization of the reader
study platform.

\subsection{Artificial Intelligence Model Construction}

\begin{figure}[!tbp]
\centering
\includegraphics[width=\linewidth,height=.62\textheight,keepaspectratio]{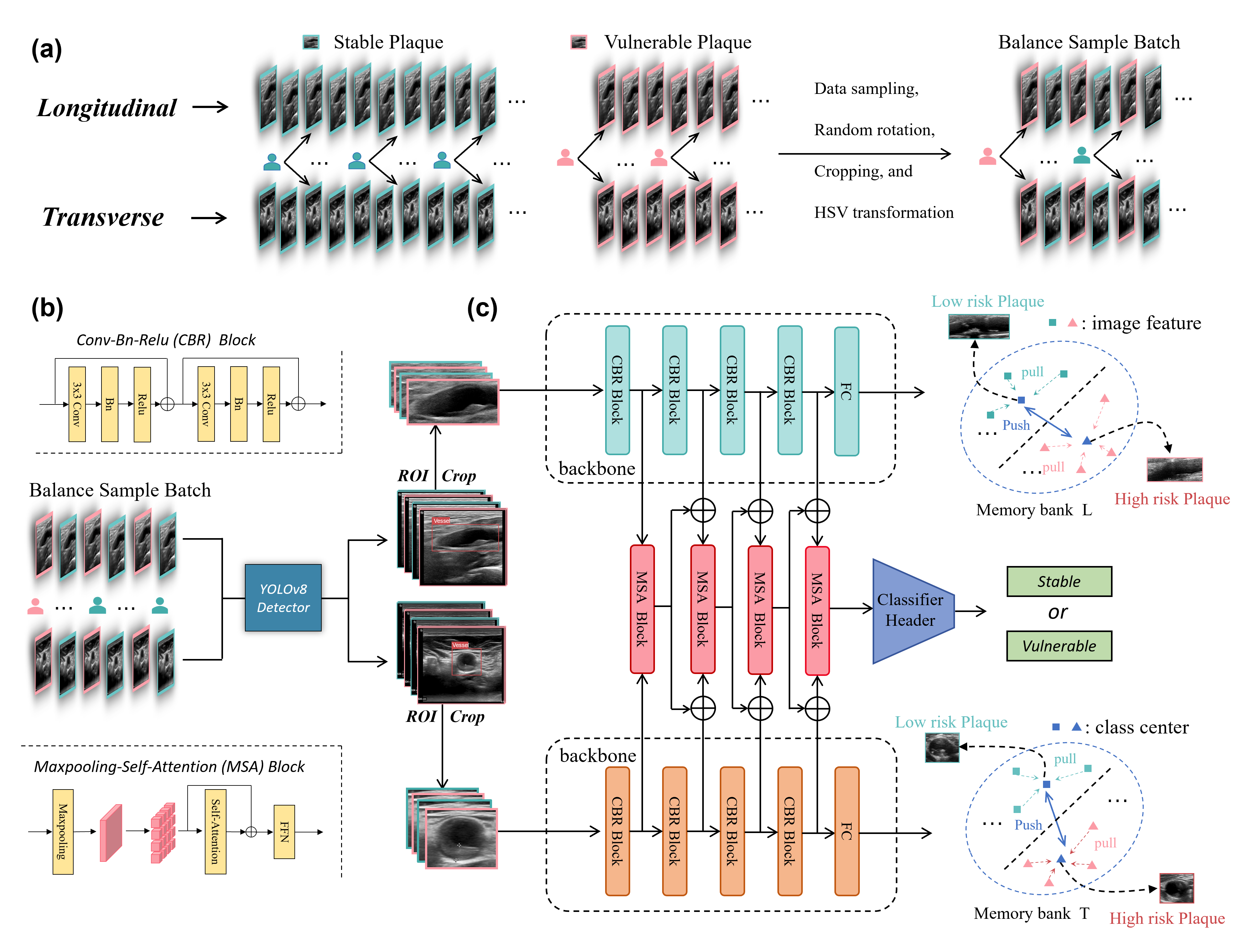}
\caption{Overall architecture of the MVP. (a)
minority-class resampling with data augmentation for balanced training,
(b) localizing the vascular region and removing irrelevant
background, and (c) a classifier with contrastive learning and
multi-scale attention fusion for robust plaque classification. ROI:
Region of Interest, HSV: Hue, Saturation, and Value transformation.}
\label{fig:8}
\end{figure}

The MVP framework was developed based on the multi-view carotid plaque
risk grading system proposed by Zhu et al.\cite{ref25} As shown
in Figure~\ref{fig:8}, the framework consists of three key components: a
data sampling strategy, a vessel detector, and a plaque classifier.
These components are designed to address three specific tasks: data
imbalance, target region localization, and plaque vulnerability
assessment, respectively. We provide a brief description of each
component of the MVP in the following sections, while additional details
are available in the Supplementary Materials page S4-S7 (Model
architecture) and S8 (Training settings). Supplementary Material Section
3.4 provides detailed information on data splitting, preprocessing,
training hyperparameters, inference classification thresholds, and
inference efficiency.

\subsubsection{Data Sampling Strategy}

Since this study included an imbalanced dataset, where stable plaque
images greatly outnumbered high-risk plaques, using a random sampling
strategy during training would cause the model to favor the majority
class. To alleviate the impact of data imbalance, we applied a data
resampling strategy. As illustrated in Figure~\ref{fig:8}a, we repeatedly
sampled from the minority class, ensuring that each batch contained an
equal number of low-risk and high-risk plaque samples to mitigate
distribution shift caused by data imbalance. In addition, random
rotation, cropping, and HSV transformation were used for data
augmentation to prevent overfitting that might result from resampling.

\subsubsection{Vessel Detector}

As shown in Figure~\ref{fig:8}b, You Only Look Once\cite{ref26}
is a mature and stable object detection architecture, and has been
widely applied in various medical image analysis
tasks.\cite{ref27} Considering the balance between detection
accuracy and computational cost, we selected You Only Look Once vision 8
(YOLOv8) to locate the vessel region before classification. The goal of
this step is to remove background regions irrelevant to the work,
reducing interference from irrelevant information and helping the
classifier learn more features from plaque regions. We illustrated the
structural details of YOLOv8 in Supplementary Material Figure
S1, and additional demonstrations of the vessel detector's performance
are provided in Supplementary Material Figure S3, S8-S9 and
Table S4. Supplementary Material, Section 4 presents the
qualitative and quantitative analyses of the detector, along with
related discussion.

\subsubsection{Plaque Classifier}

The classifier consists of three parts: a pretrained backbone to extract
features, a contrastive learning module to construct better decision
boundaries, and a multi-scale feature fusion module to integrate
information from different views. As shown in Figure~\ref{fig:8}c,
pretrained weights from ImageNet\cite{ref29} were used to
initialize ResNet-18\cite{ref28} as the backbone. It consists of
four CBR blocks that extract intermediate features and store the final
output in a memory bank. The high-dimensional features stored in the
memory bank are then used for contrastive learning. In this feature
space, features belonging to the same class are averaged to form a class
center, and all features are pulled toward their corresponding center
while being pushed away from those of other classes, thereby
constructing clearer and more discriminative decision boundaries. The
intermediate features output from CBR blocks are fed into Max-pooling
Self-Attention (MSA) blocks, which helps the model accurately locate
plaque while fusing complementary information and reducing redundancy.
Further details of MSA are provided in Supplementary Material
Figure S2. Finally, the fused multi-scale features from both views are
passed to the classification head to produce the final result.

\subsection{Statistical Analysis}

All statistical analyses were performed using Python (version 3.13) and
SPSS Statistics for Windows (version 27). Sensitivity, specificity,
accuracy, positive predictive value (PPV), negative predictive value
(NPV), and the area under the curve (AUC) were included to evaluate
models and radiologists' performance. Balanced accuracy (BACC) was
employed to assess the model performance under imbalanced data
distribution. The reliability of the results was assessed using 95\%
confidence intervals (CI), estimated via 1,000 bootstrap resampling
iterations. The Mann--Whitney U test\cite{ref30} and Chi-Square
test\cite{ref31} were used to assess differences in patient
characteristics among groups. The paired DeLong test\cite{ref32}
was employed to assess the statistically significant difference between
AI model and radiologists. The Mc-Nemar test\cite{ref33} was
employed to assess the statistically significant difference between
radiologist independence and MVP-assisted diagnosis. Two-sided P values
\textless{} 0.05 were considered statistically significant. No formal
correction for multiple comparisons was applied; therefore, these
statistical comparisons should be interpreted as exploratory.
Supplementary Material, Section 6.1 provides the definitions of
the hypotheses for the DeLong and McNemar tests.

\FloatBarrier
\section*{Data availability}

The datasets analyzed during the current study are not publicly
available due to institutional and ethical restrictions but are
available from the corresponding author on reasonable request.

\section*{Code availability}

The underlying code for this study is available in GitHub and can be
accessed via this link \url{https://github.com/dndins/MVP}.

\section*{Acknowledgements}

This work was supported by the National Natural Science Foundation of
China (No. 82201851); National Science Foundation of China
(No.62671394); the Yunnan Major Science and Technology Special Project
Program (No. 202402AA310052); the Yunnan Key Research and Development
Program (No. 202503AP140014); the Guangxi Province Science Program (No.
2024AB17023); the Shenzhen Medical Research Fund (C2401015 and
C2501040); the Young Talent Program of the Academician Fund
(YS-2022-005); and the Shenzhen High-level Hospital Construction Fund
(NCRCSZ-2023-003). The funding sources had no role in the study design,
data collection, analysis, interpretation of data, or writing of the
manuscript.

\section*{Author contributions}

Z.Z., X.Y., J.W., Y.H., and A.Z.: conception and design. Z.Z., T.Z.,
L.Z., Z.X., M.Z., Yuxue.W., R.Z., X.W., W.D., Y.X., J.S., H.L., R.N.,
J.L., Y.L., and Yu.W.: acquisition of data. Tianhong.T., W.C., Z.Z.,
Y.J., N.T., S.Y., Y.L., C.N., X.M., Jiongquan.C., N.Q., J.Y., T.S.,
D.L., and L.Y.: analysis and interpretation of data. Z.Z., T.Z., T.H.,
L.Z.: model development and experiments. Z.Z., and T.Z.: drafting the
manuscript. Junbo. C., Y.L., X.Y., Y.J., Tao.T., and H.X.: revising it
critically for important intellectual content and revising it critically
for important intellectual content. All authors read and approved the
final version of the manuscript.

\section*{Competing interests}

All authors declare no competing interests.

\section*{Correspondence and equal contribution}
\emph{\#Correspondence to:}

\emph{Qiong Wang, Guangdong Provincial Key Laboratory of Computer
Vision and Virtual Reality Technology, Shenzhen Institute of Advanced
Technology, Chinese Academy of Sciences, Guangdong, China. Email: \href{mailto:wangqiong@siat.ac.cn}{wangqiong@siat.ac.cn}}

\emph{Junbo Chen, School of Biomedical Engineering, South-Central
Minzu University, No. 182, Minzu Avenue, Hongshan District, Wuhan, Hubei
China. Email: \href{mailto:jbchen@mail.scuec.edu.cn}{jbchen@mail.scuec.edu.cn}}

\emph{Yongping Lu, Department of Ultrasound imaging, Affiliated
Hospital of Yunnan University, No. 176, Qingnian Road, Kunming, Yunnan,
China. Email:
\href{mailto:luyongp@163.com}{luyongp@163.com}}

\emph{Xin Yang, School of Biomedical Engineering, Medical School,
Shenzhen University, No.1066, XueYuan Avenue, Nanshan District,
Shenzhen, Guangdong, China. Email: \href{mailto:xinyang@szu.edu.cn}{xinyang@szu.edu.cn}}

\emph{Yong Jiang, Department of Ultrasound, Fuwai Shenzhen Hospital,
Chinese Academy of Medical Sciences, No. 12, Langshan Road, Xili Street,
Nanshan District, Shenzhen, Guangdong, China. Email:
\href{mailto:sfjiangyong@sina.cn}{sfjiangyong@sina.cn}}

\emph{*Tianhong Tang, Zhiyuan Zhu, Jiongquan Chen, Xinling Meng, and
Tong Zhang contributed equally.}

\end{document}